\documentclass[11pt,letterpaper]{article}
\usepackage[letterpaper,left=0.91in,right=0.91in,top=0.82in,bottom=0.88in,footskip=0.4in]{geometry}
\usepackage[T1]{fontenc}
\usepackage{lmodern}
\usepackage{microtype}
\usepackage{amsmath,amssymb}
\usepackage{graphicx,booktabs,array}
\usepackage{enumitem,placeins}
\usepackage{caption}
\usepackage{titlesec}
\usepackage{tikz}
\usetikzlibrary{arrows.meta}
\usepackage{cite}
\usepackage[
  colorlinks=true,
  linkcolor=inkblue,
  citecolor=inkblue,
  urlcolor=inkblue,
  pdfauthor={Zhangcong She, Teng Long, Jie Wang, Mufeng Xu, Zhiqiang Li, Pengcheng Zhou},
  pdftitle={Grasp2Use: Human-Guided Grasp Scoring for Reinforcement Learning of Functional Tool Manipulation}
]{hyperref}

\definecolor{inkblue}{HTML}{184B70}
\definecolor{seagreen}{HTML}{08675F}
\definecolor{ember}{HTML}{A34D1D}
\definecolor{slate}{HTML}{425569}
\definecolor{mist}{HTML}{E9F2F7}
\definecolor{palegreen}{HTML}{E6F3EF}
\definecolor{paletan}{HTML}{FBF0E6}
\definecolor{hairline}{HTML}{B8C9D4}
\setlist{leftmargin=1.55em,nosep,topsep=4pt}
\titleformat{\section}{\large\bfseries}{\thesection}{0.65em}{}
\titleformat{\subsection}{\normalsize\bfseries}{\thesubsection}{0.6em}{}
\titleformat{\paragraph}[runin]{\normalsize\bfseries}{}{0pt}{}
\titlespacing{\section}{0pt}{11pt plus 3pt minus 2pt}{5pt}
\titlespacing{\subsection}{0pt}{9pt plus 2pt minus 2pt}{4pt}
\titlespacing*{\paragraph}{0pt}{6pt plus 1pt minus 1pt}{0.45em}
\newcommand{\tabnote}[1]{\par\vspace{3pt}\begin{minipage}{\linewidth}\footnotesize #1\end{minipage}}
\newcommand{\field}{\mathbf{F}}
\newcommand{\xref}{\mathbf{r}}
\newcommand{\cand}{\mathbf{x}}
\newcommand{\Ep}{E_{\mathrm{prior}}}
\newcommand{\Er}{E_{\mathrm{res}}}
\newcommand{\gate}{\phi_{\mathrm{phys}}}
\newcommand{\npose}{n_{\mathrm{pose}}}
\newcommand{\nboth}{n_{\mathrm{both}}}
\newcommand{\R}{\mathbb{R}}
\newcommand{\ind}{\mathbb{I}}
\newcommand{\tight}{\mathrm{tight}}
\newcommand{\prox}{\mathrm{prox}}
\newcommand{\bmean}{\bar{S}}
\newcommand{\tup}{$\uparrow$}
\newcommand{\tdn}{$\downarrow$}
\title{Grasp2Use: Human-Guided Grasp Scoring for Reinforcement Learning of Functional Tool Manipulation}
\author{
  Zhangcong She\textsuperscript{*} \quad
  Teng Long \quad
  Jie Wang \quad
  Mufeng Xu \quad
  Zhiqiang Li \quad
  Pengcheng Zhou\textsuperscript{*}\\[3pt]
  {\small Shenzhen Yimu Technology Co., Ltd., Shenzhen, China}\\[2pt]
  {\footnotesize \textsuperscript{*}Corresponding authors:
    \href{mailto:zhangcongshe1@gmail.com}{\texttt{zhangcongshe1@gmail.com}},
    \href{mailto:zhoupc1988@gmail.com}{\texttt{zhoupc1988@gmail.com}}}
}
\date{}
\makeatletter
\renewcommand{\maketitle}{%
  \begingroup\centering
  {\fontsize{17}{20}\selectfont\bfseries
    Grasp2Use: Human-Guided Grasp Scoring for\\
    Reinforcement Learning in Functional Tool Manipulation\par}
  \vskip 7pt {\normalsize\@author\par}\vskip 9pt
  \endgroup}
\makeatother
\begin{document}
\makeatletter\global\@topnum\z@\makeatother
\maketitle

\noindent\begin{minipage}{\linewidth}
  \centering
  \includegraphics[width=0.9\linewidth]{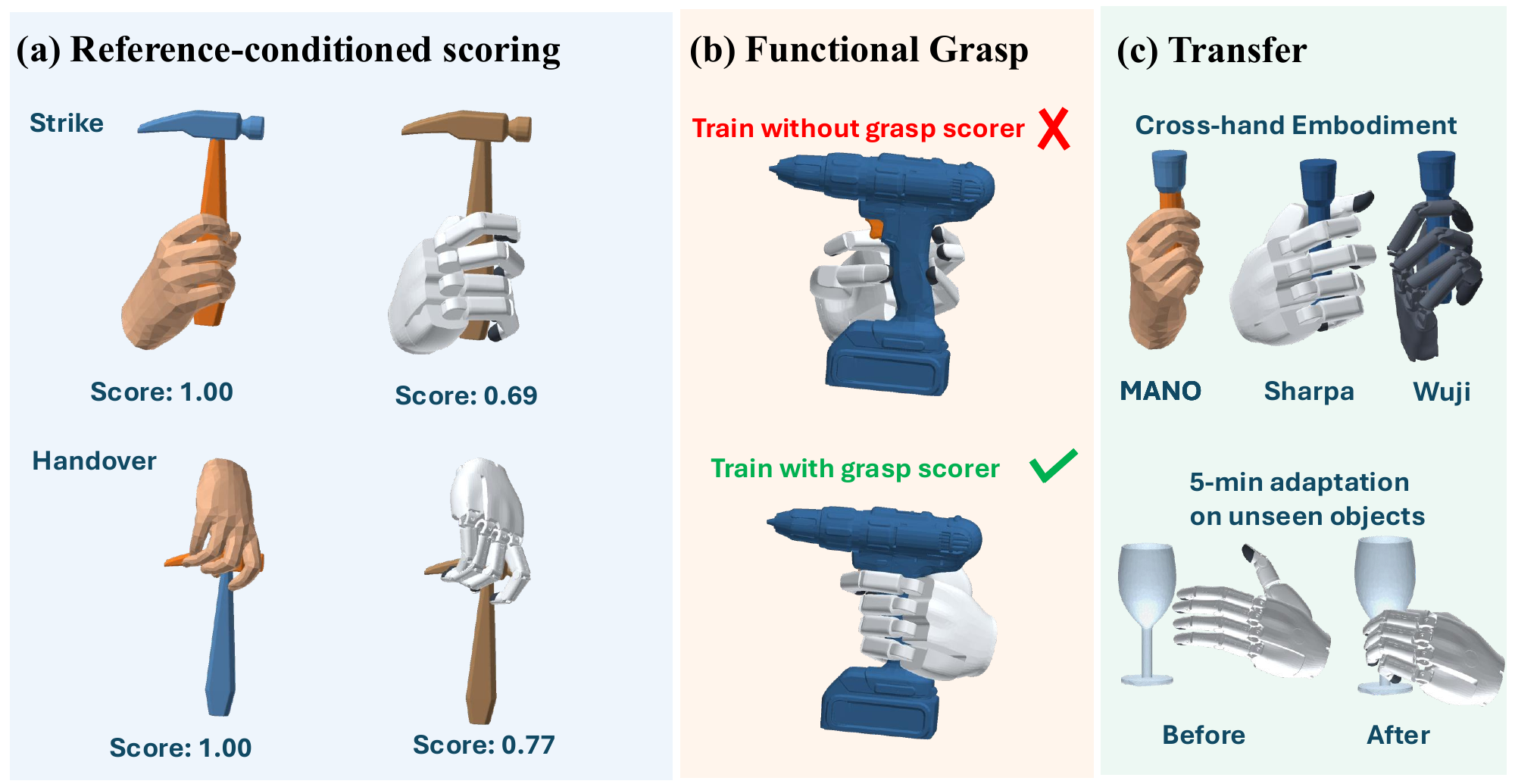}
  \captionsetup{hypcap=false}\captionof{figure}{\textbf{Overview of Grasp2Use.}
\textbf{(a)} Conditioning on a single human reference (left) distinguishes \emph{Strike} and \emph{Handover} grasps on a Sharpa hand (right), with frozen-scorer values shown below.
\textbf{(b)} On a power drill, training with our frozen grasp scorer yields a functional, trigger-ready grasp with higher score than training without the scorer.
\textbf{(c)} The same frozen scorer transfers zero-shot across MANO, Sharpa, and Wuji hands.}
  \label{fig:showsim}
\end{minipage}\par

\begin{abstract}\noindent
Dexterous tool grasping is purpose-dependent, as the same tool requires different grasps for different tasks and a geometrically valid grasp may still block functional use or become unstable under disturbance. However, reinforcement learning policies for dexterous hands lack functional-use supervision and often fail to learn task-appropriate grasps. Humans instead rely on a demonstrator’s grasp to learn new tool use. Inspired by this, we introduce Grasp2Use, which couples a human-guided grasp scorer with reinforcement learning to acquire task-specific functional grasps. The scorer network is trained offline to reward contacts aligned with the human reference via a geometric distance term and penalize mismatched contacts via a learned residual; once trained, it is frozen and used as a plug-in reward module for RL. The frozen scorer transfers zero-shot across MANO, Sharpa, and Wuji hands on 33 OakInk categories. On six articulated tools, it raises the five-cycle actuation success rate under disturbances from 41.9\% to 72.5\% over the unscored baseline. Different human references also directly steer the learned grasp, with a single Sharpa policy reaching 91.4\% switching accuracy under identical initial object poses. Overall, Grasp2Use turns human contact priors into scalable, transferable rewards, offering a practical route toward general dexterous tool manipulation.
\end{abstract}

\section{Introduction}
\label{sec:intro}

A robot can bring a hammer to the same pose by grasping either the head or the handle. Holding the head leaves the handle accessible for handover, whereas gripping the handle provides leverage for striking (Fig.~\ref{fig:showsim}a). Similarly, operating a trigger sprayer requires one finger to pull the trigger while the others stabilize the bottle, and cutting with scissors demands independent control of both handles. Although rewards for lifting and pose tracking can train a reinforcement learning (RL) policy to transport a tool~\cite{kedia2026simtoolreal}, standard RL formulations lack an explicit supervision signal for whether the resulting contacts actually support downstream use. To supply this missing guidance without handcrafted, tool-specific rules, we design a human-guided grasp scorer that steers RL policies toward functional grasps (Fig.~\ref{fig:showsim}b).

A natural source of such supervision is human demonstration: even a single static frame reveals where the palm should rest, which fingers support the tool, and which are positioned to actuate it~\cite{yang2022oakink}. Earlier approaches typically retarget a demonstrated grasp to a target robot hand before policy learning~\cite{huang2025fungrasp}, or map contact regions across embodiments to guide control~\cite{lin2026fungraspzero}. Rather than prescribing a target joint configuration or an approach trajectory, we use the observed contact pattern directly as a \emph{functional reference} to evaluate the robot's current grasp. In this way, the policy remains free to discover its own reaching and finger motions while converging to the intended contact structure.

Evaluating a robotic grasp against a single human reference, however, remains challenging.
Because human and robotic hands differ in morphology, scale, and actuation, functional equivalence cannot be judged directly in joint space.
More fundamentally, functional suitability is highly asymmetric with respect to geometry: noticeable variations in hand shape or object proportions can leave tool usability intact, whereas a slight palm twist or finger shift can displace an actuating finger from a trigger or obstruct a moving part.
An effective evaluation signal must therefore accommodate benign cross-embodiment and cross-object variation, decisively penalize functionally incompatible holds, and remain sufficiently smooth near a valid grasp to guide closed-loop refinement.

To address these limitations, we introduce \textbf{Grasp2Use}, a grasp scorer conditioned on a single human reference and its target contact region. Both human and robot grasps are represented in the object's coordinate frame via a palmar contact field and a palm-size-normalized geometric descriptor, enabling direct comparison across embodiments without retargeting. Within this shared representation, a continuous geometric prior provides fine-grained feedback near the reference, while a learned nonnegative residual energy---trained offline on progressively perturbed human grasps---suppresses mismatched contacts without overriding poor geometric alignment. Once trained, the scorer is frozen and serves as a plug-in scalar reward module for RL, shaping grasp acquisition and gating task progression.

We build and validate our framework on OakInk~\cite{yang2022oakink}. Specifically, we train the scorer on real-object grasps from 10 tool categories and evaluate its zero-shot transfer across the remaining 23 unseen categories as well as two robotic hands (Sharpa and Wuji; Fig.~\ref{fig:showsim}c). In simulation, we use the frozen scorer to train a single multi-intention policy on 30 tools (14 real and 16 virtual) and test its ability to switch grasps on demand, including on references held out from policy training. Finally, to verify that scorer-guided grasps translate into physical tool operation, we post-train policies on six articulated tools (three drills and three sprayers) and measure actuation success solely from trigger motion, independently of the scorer. Our main contributions are threefold:
\begin{itemize}[leftmargin=1.55em,topsep=3pt,itemsep=4pt,parsep=0pt]
  \item \textbf{Cross-object, cross-hand functional grasp scorer.} We design a reference-conditioned grasp evaluator built on an object-centric palmar contact field, palm-normalized geometric descriptors, a physical validity gate, and a residual energy formulation combining a continuous geometric prior with a learned nonnegative penalty.
  \item \textbf{Scorer-guided RL pipeline for functional tool manipulation.} We integrate the frozen scorer into an object-centric RL framework in which a single human reference conditions both the policy and the evaluator. To stabilize multi-tool, multi-intention learning, we introduce post-lift peak-improvement rewards, score-modulated waypoint bonuses with a progressive score--pose curriculum, and group-normalized actor advantages.
  \item \textbf{Systematic simulation benchmarks across objects, intentions, and hands.} We conduct extensive evaluations spanning 12,086 grasps across 33 categories, three hand embodiments (MANO, 22-DoF Sharpa, and 20-DoF Wuji) on 30 tools, multi-intention control on 30 tools, and disturbance-robust tool actuation on six articulated tools. Our scorer improves top-1 retrieval over the geometric prior by 7.0 percentage points on seen categories and 2.6 on held-out categories; a single Sharpa policy achieves 91.4\% intention-switching accuracy under identical initial object poses and raises five-cycle actuation success under disturbance from 41.9\% to 72.5\%.
\end{itemize}

\begin{figure}[t]
  \centering
  \includegraphics[width=\linewidth]{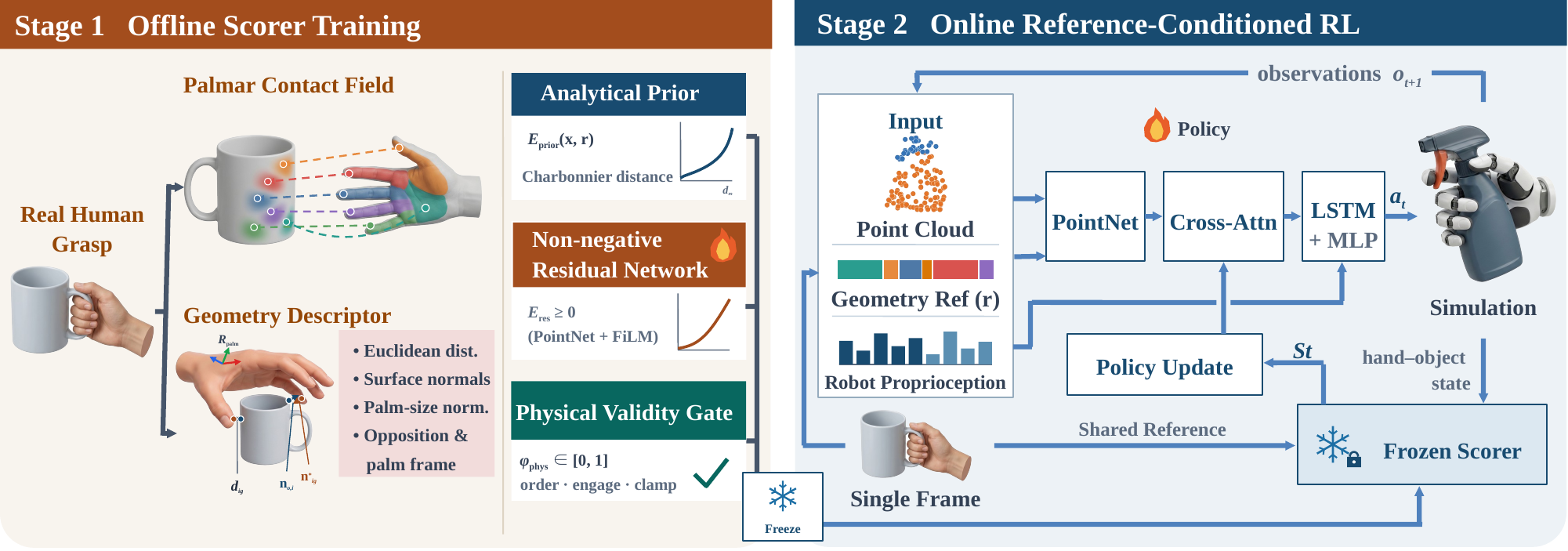}
  \caption{\textbf{Two-stage Grasp2Use pipeline.} \textbf{Stage~1 (Offline Scorer Training):} Each real human grasp is encoded into an object-centric palmar contact field and a palm-size-normalized geometry descriptor. An analytical Charbonnier prior $\Ep$, a nonnegative residual network $\Er\geq 0$, and a physical validity gate $\gate\in[0,1]$ combine into the scalar scorer, which is frozen after offline training. \textbf{Stage~2 (Online Reference-Conditioned RL):} A single human reference frame feeds both the frozen scorer and the policy. At each step in simulation, the frozen scorer evaluates the hand--object state to produce $S_t$ for policy updates while returning observations $o_{t+1}$.}
  \label{fig:pipeline}
\end{figure}

\section{Related Work}
\label{sec:related_work}

\paragraph{Cross-embodiment grasp retargeting and synthesis.}
A common way to transfer human grasps to robotic hands is to solve explicitly for robot joint targets or trajectories.
Retargeting methods map human motion or demonstrations into robot commands~\cite{qin2022dexmv,qin2023anyteleop}, dynamically feasible trajectories~\cite{pan2026spider}, or contact-force-preserving targets~\cite{card2026}, while paired datasets such as HRDexDB align human and robot grasps offline~\cite{hrdexdb2026}.
To avoid hand-specific joint mapping, contact-based synthesis methods optimize static robot poses from estimated contact maps or hand--object point distances~\cite{grady2021contactopt,li2023gendexgrasp,cedex2025,wei2024dro}.
Both lines of work treat transfer as \emph{generation}---producing a target robot pose or trajectory prior to control.
Grasp2Use adopts a shared object-centric contact representation, but uses it for direct cross-hand \emph{evaluation}: trained solely on human grasps, our scorer compares any robot hand directly against a single human reference frame without retargeting or paired robot data.
We use retargeting only to generate scorer-blind test candidates.

\paragraph{Functional grasping and human-prior rewards.}
Human interaction datasets---including ContactDB, OakInk, AffordPose, and DexFuncGrasp---show how contact patterns vary with object geometry and intended use~\cite{brahmbhatt2019contactdb,yang2022oakink,jian2023affordpose,dexfuncgrasp2024}.
To turn such priors into closed-loop controllers, prior works extract hand-pose priors from video~\cite{mandikal2022dexvip}, match affordances in an eigengrasp space~\cite{agarwal2023dexfunc}, adapt human motion priors~\cite{afforddex}, or edit demonstrations to control grasp style and location~\cite{demofungrasp2025}.
Most closely related to our setting, FunGrasp retargets a human grasp to the target hand before policy learning~\cite{huang2025fungrasp}, while FunGrasp-Zero maps contact regions across hands to construct a guiding potential field for a shared policy~\cite{lin2026fungraspzero}.
When human demonstrations instead supervise RL through learned rewards, adversarial discriminators such as AMP~\cite{peng2021amp} separate positive and negative poses but tend to saturate far from or near contact.
Grasp2Use decouples grasp evaluation from policy learning by combining a smooth geometric prior with a learned nonnegative residual energy; once frozen, this scalar scorer transfers across hands and allows a single policy to switch functional grasps on demand.

\paragraph{From grasp acquisition to dexterous tool use.}
Classical grasp metrics quantify resistance to external wrenches~\cite{ferrari1992planning}, and generalizable dexterous policies acquire stable grasps or track object poses across diverse geometries~\cite{xu2023unidexgrasp,wan2023unidexgrasp++,qin2022dexpoint,kedia2026simtoolreal}, yet neither specifies the contacts required to operate a tool without blocking moving parts.
Recent tool-use methods adapt grasps online to reduce slip~\cite{gupta2026grasp} or learn articulated manipulation from synthesized keyframes~\cite{yin2026mana}.
Building on the object-centric pose-tracking formulation of SimToolReal~\cite{kedia2026simtoolreal}, we test whether conditioning grasp acquisition on a frozen human contact scorer improves downstream articulated tool actuation under disturbance.

\section{Method}
\label{sec:method}
Grasp2Use decouples offline functional grasp evaluation (Stage~1) from online closed-loop control (Stage~2), as illustrated in Fig.~\ref{fig:pipeline}.
Conditioned on a single human reference frame---a 3D human hand pose on an object together with its target region---our core module assigns a scalar score $S\in[0,1]$ to any candidate hand without kinematic retargeting or demonstration trajectories.
We present the method in two parts: building the scorer (Secs.~\ref{sec:repr}--\ref{sec:energy}) and deploying it in reinforcement learning (Secs.~\ref{sec:rl_integration}--\ref{sec:policy}).
Sec.~\ref{sec:repr} maps human and robotic hands into a shared object-centric contact field, a 61-dimensional grasp descriptor, and a geometric validity gate.
Sec.~\ref{sec:energy} combines an analytical geometric prior with a nonnegative neural residual trained offline on perturbed human grasps.
Sec.~\ref{sec:rl_integration} integrates the frozen scorer into online RL through post-lift improvement rewards, score-gated waypoint curricula, and per-reference advantage normalization.
Finally, Sec.~\ref{sec:policy} details the reference-conditioned policy architecture and simulation environment.

\subsection{Representing hand--object contact}
\label{sec:repr}
\paragraph{Shared geometry.}
We represent a MANO hand~\cite{mano} and a robot hand using the same six anatomical groups, indexed by $g=1,\ldots,6$ in the order palm, thumb, index, middle, ring, and little finger.
The hand state $H$ contains palmar surface samples, their outward normals and group assignments, a palm frame, a palm scale $L_{\mathrm{palm}}$, and a chirality flag for mirroring left and right hands.
The object $O$ has $M=128$ surface samples $\mathbf p_i$ with unit outward normals $\mathbf n_{o,i}$, a bounding-box diagonal $L_{\mathrm{obj}}$, and a binary mask $m_i^{(r)}$ marking the target region for the selected reference.

\paragraph{Contact field.}
We express both surfaces in the object frame. For each object sample $i$ and group $g$, let $\mathbf q^*_{ig}$ be the nearest palmar sample, $\mathbf n^*_{ig}$ its normal, and $d_{ig}=\|\mathbf p_i-\mathbf q^*_{ig}\|_2$. We downweight dorsal and grazing contacts using the factors
\begin{equation}
 a_{ig}=\operatorname{sigmoid}\!\left(
 \frac{(\mathbf p_i-\mathbf q^*_{ig})^\top\mathbf n^*_{ig}+\delta_f}{\tau_f}\right),
 \qquad b_{ig}=0.25+0.75\,\big|(\mathbf n^*_{ig})^\top\mathbf n_{o,i}\big|,
 \label{eq:front}
\end{equation}
where $\delta_f$ sets the offset and $\tau_f$ controls the transition width.
A narrow kernel localizes contact, and a wider kernel retains proximity information as the fingers approach the object. With $\sigma_{\tight}=0.14L_{\mathrm{palm}}$ and $\sigma_{\prox}=0.36L_{\mathrm{palm}}$, their responses are
\begin{equation}
 c_{ig}^{\tight}=\exp\!\left(-\frac{d_{ig}^2}{2\sigma_{\tight}^2}\right)a_{ig}b_{ig},
 \qquad
 c_{ig}^{\prox}=\exp\!\left(-\frac{d_{ig}^2}{2\sigma_{\prox}^2}\right)(0.25+0.75a_{ig}).
 \label{eq:contact_kernels}
\end{equation}
Each row of the field $\field\in\R^{M\times20}$ concatenates $\mathbf p_i/L_{\mathrm{obj}}$, $\mathbf n_{o,i}$, $m_i^{(r)}$, both sets of six responses, and the strongest finger response $\max_{2\leq g\leq 6} c_{ig}^{\tight}$.

\paragraph{Single-frame descriptor.}
We use the same 61-dimensional representation for the human reference $\xref$ and the current grasp $\cand$. The first 37 entries describe the six contact-weighted centroids in normalized coordinates relative to the target region (18), peak responses (6), palm rotation matrix (9), fraction of contact on the target region (1), and normalized target centroid (3).
On a thin handle, the contact centroids on opposite faces can be nearly identical. We therefore use $(c_{ig}^{\tight})^3$ to emphasize the strongest contacts when aggregating object normals for each group (18 entries). Six additional terms describe how the thumb or palm opposes the fingers across the object.

\paragraph{Physical validity.}
A separate gate $\gate=\phi_{\mathrm{order}}\,\phi_{\mathrm{engage}}\,\phi_{\mathrm{clamp}}\in[0,1]$ penalizes lateral finger crossings, insufficient engagement of multiple groups, and lack of opposition between the thumb or palm and the fingers. These geometric checks provide no guarantee of force closure.

\subsection{Learning a reference-conditioned score}
\label{sec:energy}
We measure the discrepancy between $\cand$ and $\xref$ with a distance $d_m$ that weights contact centroids, activations, palm orientation, surface normals, and opposition equally. Applying the same 3D rotation to both descriptors leaves this distance unchanged. A smooth Charbonnier penalty~\cite{charbonnier1997} converts the distance to an energy. We combine the prior and residual as follows.
\begin{align}
 \Ep(\cand,\xref) &= w_p\left(\sqrt{d_m(\cand,\xref)^2+\varepsilon^2}-\varepsilon\right),
 \qquad
 \Er(\field,\cand,\xref)=\operatorname{softplus}\!\left(f_\theta(\field,\cand,\xref)\right),
 \label{eq:energy}\\
 E_\theta&=\Ep+\Er,\qquad
 S(H,O\mid\xref)=\gate(H,O)\exp(-E_\theta).
 \label{eq:energy_score}
\end{align}
Here $f_\theta$ encodes $\field$ with a two-layer PointNet~\cite{qi2017pointnet} using feature-wise linear modulation (FiLM)~\cite{perez2018film}. It combines this embedding with $\cand$, $\xref$, $|\cand-\xref|$, and the elementwise product $\cand\odot\xref$.
Nonnegativity gives the bound $0\leq S\leq\gate\exp(-\Ep)\leq1$. The residual can suppress high scores assigned by the prior, but it cannot recover a valid grasp that the prior scores poorly. The bound alone does not imply monotonicity along an approach trajectory. We test this property empirically in Appendix~\ref{app:settings} (Table~\ref{tab:fullsweep}).

\paragraph{Training examples.}
We perturb each human grasp in pose, shape, and mesh space to form a sequence of six levels $L_0,\ldots,L_5$. The first two levels define the neighborhood of an acceptable grasp. We sample three kinds of sequences.
\begin{itemize}
\item \textbf{Rigid perturbations (37.5\%).} We use the original grasp as both candidate and reference at $L_0$, then perturb it by 2--6\,mm and $2^\circ$--$6^\circ$ at $L_1$.
\item \textbf{Shape perturbations (37.5\%).} We vary MANO shape, finger flexion, hand scale, and object thickness about the contact pivot at $L_1$. We encourage a small residual for these nearby variations.
\item \textbf{Cross-object pairs (25\%).} We select another human grasp with the same category and intent on a different object, subject to $d_m<0.62$. Using this grasp as the reference, we encourage a small residual at $L_0$.
\end{itemize}
Levels $L_2$--$L_4$ progressively misalign the grasp through translation, rotation about the contact pivot, approach with finger opening, or combined perturbations. Offsets reach 12.5\,cm and rotations reach $125^\circ$. At $L_5$, we shift contact to an incorrect part, flip the hand by $140^\circ$--$180^\circ$, permute fingers, or pair grasps with different intents and large geometric discrepancies.

\paragraph{Objective.}
We minimize the weighted sum
\begin{equation}
 \mathcal L=\lambda_{\mathrm{pos}}\mathcal L_{\mathrm{pos}}+\mathcal L_{\mathrm{cal}}
 +\lambda_{\mathrm{neg}}\mathcal L_{\mathrm{neg}}
 +\lambda_{\mathrm{rank}}\mathcal L_{\mathrm{rank}}
 +\lambda_{\mathrm{xm}}\mathcal L_{\mathrm{xm}}.
 \label{eq:energy_loss}
\end{equation}
The first three terms favor low energies for positives, calibrate intermediate levels $L_2$--$L_4$, and penalize low energies for $L_5$ negatives. The ranking term uses a softplus margin to favor $E_\theta(L_a)<E_\theta(L_b)$ for $a<b$. The final term penalizes incompatible pairs formed by shuffling references. Since the learned branch can depend on orientation, we jointly rotate the field and both descriptors using rotations drawn from the uniform Haar measure on $\mathrm{SO}(3)$.

\subsection{Using the score in reinforcement learning}
\label{sec:rl_integration}
At reset, we sample a mode $m$ and draw one human reference uniformly from its pool. The policy and scorer share the sampled reference throughout the episode. The base reward encourages fingertip approach to the target region, lifting, and object keypoint tracking.

\paragraph{Rewarding improvements after lift.}
Rewarding a good grasp at every step can favor holding still. Let $S_t$ denote the current score, $S_{t-1}^{\max}$ its previous maximum, and $B_t$ the waypoint bonus. The improvement reward and scaled bonus are
\begin{equation}
 r_{\mathrm{peak},t}=\lambda_{\mathrm{pot}}\,\ind[\mathrm{lifted}_t]\,[S_t-S_{t-1}^{\max}]_+,
 \qquad
 \widetilde B_t=B_t\big[\beta_{\min}+(1-\beta_{\min})S_{\mathrm{latest}}\big],
 \label{eq:shaping}
\end{equation}
where $[u]_+=\max(0,u)$ and $S_{\mathrm{latest}}$ is the most recent grasp score available when the waypoint bonus is computed. Maintaining the same peak earns no further improvement reward. The floor $\beta_{\min}$ preserves a waypoint incentive while the policy is learning to grasp.

\paragraph{Waypoint curriculum.}
A waypoint is complete when the following conditions hold for $K_{\mathrm{hold}}$ consecutive steps.
\begin{equation}
 \mathrm{lifted}_t,\quad
 \|\mathbf p_{o,t}-\mathbf p_{g,t}\|_2\leq\epsilon_m,\quad
 \theta_{\mathrm{ax},t}\leq\epsilon_{\mathrm{rot}},\quad
 S_t\geq\tau_m .
 \label{eq:gated_success}
\end{equation}
Here $\mathbf p_{o,t}$ and $\mathbf p_{g,t}$ are the object and goal positions, and $\theta_{\mathrm{ax},t}$ is the angle between the current and target principal axes. Roll about that axis is unconstrained. We use $\epsilon_{\mathrm{rot}}=60^\circ$ and list the reward weights in Appendix~\ref{app:settings}. Each mode first raises the score threshold $\tau_m$ from zero to $\tau_{\max}$, then tightens the position tolerance $\epsilon_m$ toward $\epsilon_{\min}$.

\paragraph{Balancing modes.}
Since returns vary across tools and intents, we normalize actor advantages within each reference group $j$ while leaving critic targets unchanged. For sample $i$ in group $j(i)$, we use
\begin{equation}
 \widehat A_i=\operatorname{clip}\!\left(
 \frac{A_i-\mu_{j(i)}}{\max(\sigma_{j(i)},\,\alpha\sigma_{\mathrm{global}})},-c,c\right),
 \label{eq:per_ref_adv}
\end{equation}
where $\mu_j$ and $\sigma_j$ are the group mean and standard deviation. The global floor limits amplification for groups with little variation, and $c$ limits the magnitude of the normalized advantage.

\subsection{Policy and simulator}
\label{sec:policy}
We build on SimToolReal~\cite{kedia2026simtoolreal} in Isaac Lab~\cite{mittal2025isaaclab} and train with SAPG~\cite{singla2024sapg}.
At 60\,Hz, the policy outputs 29 joint position targets for a KUKA iiwa14 arm with seven degrees of freedom (DoF) and a 22-DoF Sharpa left hand. A smooth, bounded sequence of target poses starts in a reachable region above the table.

The actor observes the reference $\xref$, proprioception including palm orientation in the object frame, and the per-point feature vector
\begin{equation}
 \mathbf u_i^{(r)}=
 [\,\mathbf p_i^{w}-\mathbf p_{\mathrm{palm}}^{w},\
 \mathbf n_{o,i}^{w},\ m_i^{(r)},\ s_{\mathrm{ax},i}^{(r)},\ \Delta\mathbf g_i\,]\in\R^{11}.
 \label{eq:obs}
\end{equation}
The superscript $w$ denotes world coordinates, $s_{\mathrm{ax},i}^{(r)}$ is a scalar axial feature, and $\Delta\mathbf g_i$ is the point's 3D goal offset.
Both actor and asymmetric critic use a PointNet whose per-point layers are modulated by the reference through FiLM. Six hand-group queries pool features by cross-attention~\cite{vaswani2017attention} alongside global max pooling. We combine these features with layer-normalized proprioception~\cite{ba2016layer} and process them with an LSTM~\cite{hochreiter1997lstm} followed by a multilayer perceptron.

\section{Experiments and Results}
\label{sec:experiments}
We evaluate Grasp2Use across offline scoring properties and closed-loop robotic tool manipulation in simulation.
Sec.~\ref{subsec:exp_setup} details our computing hardware, simulation environments, robotic platforms, datasets, and baselines.
Sec.~\ref{subsec:exp_scorer} evaluates the frozen scorer $S$ offline across three tests: (1) cross-object matching and part/intent separation across 33 OakInk categories, (2) zero-shot transfer across MANO, Sharpa, and Wuji hands on 30 benchmark tools, and (3) an ablation of the energy components on incompatible grasps (with near-contact approach and rotation sweeps reported in Appendix~\ref{app:settings}).
Sec.~\ref{subsec:exp_rl} evaluates reference-conditioned multi-intention RL on 30 tools, including switching under matched initial poses and generalization to held-out references.
Finally, Sec.~\ref{sec:actuation_stability} tests whether scorer-guided grasps translate into scorer-independent five-cycle articulated tool actuation under external disturbances.

\subsection{Experimental setup}
\label{subsec:exp_setup}

\paragraph{Hardware, simulators, and robotic platforms.}
All offline scorer training, policy learning, and simulation rollouts run on a single NVIDIA RTX~6000D GPU.
Closed-loop RL training and evaluation (Secs.~\ref{subsec:exp_rl}--\ref{sec:actuation_stability}) are built on SimToolReal~\cite{kedia2026simtoolreal} in Isaac Lab~\cite{mittal2025isaaclab} using SAPG~\cite{singla2024sapg} at 60\,Hz, controlling a 7-DoF KUKA iiwa14 arm equipped with a 22-DoF Sharpa left hand (29\,DoF total).
For offline cross-hand scoring (Sec.~\ref{subsec:exp_scorer}), we evaluate the same frozen scorer across human MANO grasps, the 22-DoF Sharpa hand, and the 20-DoF Wuji hand.
Robot candidates in this offline test are produced by two scorer-blind generators: collision-free inverse kinematics (IK) fitted to 21 MANO keypoints, and SPIDER~\cite{pan2026spider}, which optimizes wrist and finger trajectories under contact and gravity via sampling-based model predictive control in MuJoCo~\cite{todorov2012mujoco}.
Retargeting is strictly confined to offline evaluation.

\paragraph{Datasets, splits, and training.}
All benchmarks build on OakInk~\cite{yang2022oakink}, where \emph{real} and \emph{virtual} distinguish the origins of object meshes.
We train a single scorer--policy pair ($S$, $\pi$).
The scorer $S$ is trained solely on 318 real human grasps across 25 real objects from ten tool categories (\emph{flashlight, frying pan, hammer, knife, pincer, power drill, screwdriver, toothbrush, trigger sprayer, wrench}) spanning four intents (\emph{use, handover, liftup, hold}), completing in under one minute.
All virtual meshes and the remaining 23 OakInk categories are strictly excluded from scorer training.
We keep $S$ frozen throughout all experiments and use it to train the multi-intention RL policy $\pi$ on 30 benchmark tools (14 real and 16 virtual; only $\pi$ observes virtual meshes during training).
For physical actuation testing (Sec.~\ref{sec:actuation_stability}), we further post-train policies on six articulated tools (three drills and three sprayers).
Validation splits and optimization hyperparameters are detailed in Appendix~\ref{app:settings}.

\paragraph{Baselines.}
For offline scoring, we compare $S$ against the analytical prior alone ($\gate\exp(-\Ep)$) and a controlled AMP-style least-squares binary classifier~\cite{peng2021amp} trained on the identical backbone, descriptors, perturbation sequences, and optimizer schedule (Appendix~\ref{app:settings}).
For closed-loop control, we compare Grasp2Use against SimToolReal~\cite{kedia2026simtoolreal} and an affordance-only ablation (\emph{Without scorer}) that retains the PointNet and target mask while omitting the scorer's peak reward, waypoint bonus modulation, and training gate.

\subsection{Offline evaluation of the scorer}
\label{subsec:exp_scorer}

\begin{figure}[t]
  \centering
  \includegraphics[width=\linewidth]{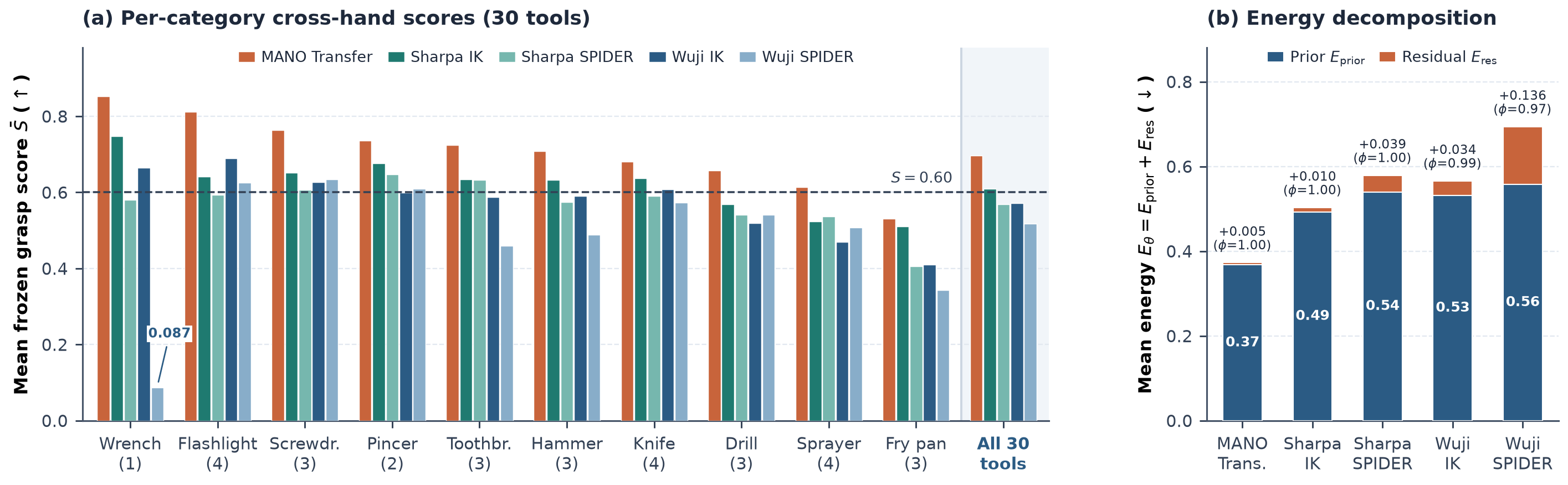}
  \caption{\textbf{Zero-shot scoring across 30 tools and three hand embodiments.} \textbf{(a)} Per-category mean frozen scores $\bar{S}$ (tool counts in parentheses, sorted by MANO transfer score) and weighted 30-tool means (shaded column) for MANO transfer alongside scorer-blind IK and SPIDER candidates on Sharpa (22 DoF) and Wuji (20 DoF); the dashed line marks $S=0.60$. \textbf{(b)} Stacked mean energy decomposition $E_\theta=\Ep+\Er$ and physical validity gate $\phi=\gate$ across all 30 tools: on valid cross-hand grasps, $\Er$ remains small while $\Ep$ governs fine calibration.}
  \label{fig:cross_hand_scores}
\end{figure}

This section evaluates the frozen scorer $S$ offline across three complementary tests:
(1) cross-object matching and part/intent separation across all 33 OakInk categories, comparing $S$ against the analytical prior and the AMP-style binary classifier (Table~\ref{tab:oakink_33cat});
(2) zero-shot transfer across embodiments, scoring transferred MANO grasps alongside scorer-blind Sharpa and Wuji candidates on the 30 benchmark tools (Fig.~\ref{fig:cross_hand_scores}); and
(3) an ablation of the energy components that isolates the analytical prior and the learned residual on matched versus incompatible grasps across 20 modes (Fig.~\ref{fig:energy_ablation}).
Supplementary near-contact approach and rotation sweeps appear in Appendix~\ref{app:settings} (Table~\ref{tab:fullsweep}).

\paragraph{(1) Cross-object and zero-shot scoring on OakInk.}
We evaluate $S$ across all 33 OakInk categories (597 objects, 12,086 grasps) on two single-reference protocols, comparing against the analytical prior and the controlled binary classifier introduced in Sec.~\ref{subsec:exp_setup}.
First, in \emph{cross-object matching}, we take one human grasp on a real object as the reference, rank all candidate grasps on a distinct virtual object of the same category (about 28 candidates per object on average), and measure how often the corresponding grasp ranks first (\textbf{Top-1}) along with its average position (\textbf{Mean Rank}).
Second, in \emph{part and intent separation}, we score all grasps against one reference and measure how much higher the scorer rates grasps on the same object part over wrong parts (\textbf{Part Gap}: score difference; \textbf{Part Ratio}: median same-to-wrong score ratio) and grasps sharing the same functional intent over different intents (\textbf{Intent Gap}).

\begin{table}[t]
\centering\small
\caption{\textbf{Single-reference scoring on OakInk (33 categories, 597 objects, 12,086 grasps).} All cross-embodiment scorers are evaluated on identical point clouds and single-frame references. Bold marks the best result per column within each split.}
\label{tab:oakink_33cat}
\setlength{\tabcolsep}{4.5pt}
\begin{tabular*}{\linewidth}{@{\extracolsep{\fill}}l rr rrr@{}}
\toprule
& \multicolumn{2}{c}{Cross-object matching} & \multicolumn{3}{c}{Part \& intent separation}\\
\cmidrule(lr){2-3}\cmidrule(lr){4-6}
Method & Top-1 (\%) \tup & Mean Rank \tdn & Part Gap \tup & Part Ratio \tup & Intent Gap \tup\\
\midrule
\multicolumn{6}{@{}l}{\emph{Seen categories (10 tool categories)}}\\
Random chance            & 16.0 & 14.25 & --     & --            & --\\
Analytical prior         & 59.2 &  3.56 & +0.193 & 1.60$\times$  & +0.105\\
Binary classifier (AMP)  & 63.1 &  6.53 & +0.183 & 3.39$\times$  & \textbf{+0.165}\\
\textbf{Grasp2Use (ours)}& \textbf{66.2} & \textbf{2.58} & \textbf{+0.200} & \textbf{5.83$\times$} & +0.159\\
\midrule
\multicolumn{6}{@{}l}{\emph{Held-out categories, zero-shot (23 unseen categories)}}\\
Random chance            & 12.2 & 14.92 & --     & --            & --\\
Analytical prior         & 48.4 &  6.26 & +0.091 & 1.20$\times$  & +0.086\\
Binary classifier (AMP)  & 44.6 & 11.54 & +0.119 & 1.82$\times$  & +0.089\\
\textbf{Grasp2Use (ours)}& \textbf{51.0} & \textbf{5.17} & \textbf{+0.135} & \textbf{2.21$\times$} & \textbf{+0.130}\\
\bottomrule
\end{tabular*}
\tabnote{Cross-object matching covers 5,541 real-to-virtual queries across eligible splits (16 seen category--mask runs and 17 held-out categories), averaged equally over runs. Separation metrics average over runs containing both matching and mismatching grasps (19 seen runs; 16 held-out categories for parts and 23 for intents). Validation-only and per-mode splits are reported in Appendix~\ref{app:settings}.}
\end{table}

As shown in Table~\ref{tab:oakink_33cat}, adding the nonnegative residual over the analytical prior raises Top-1 matching from 59.2\% to 66.2\% on seen categories (+7.0 points) and from 48.4\% to 51.0\% on the 23 unseen categories (+2.6 points), while increasing the seen Part Ratio from $1.60\times$ to $5.83\times$ by strongly suppressing wrong-part grasps.
Compared with the binary classifier, Grasp2Use generalizes much better to unseen categories: it improves zero-shot Top-1 by 6.4 percentage points (51.0\% versus 44.6\%), cuts Mean Rank by more than half (5.17 versus 11.54), and widens Intent Gap by 46\% (+0.130 versus +0.089).

Exact matching accuracy also depends on how many plausible grasps compete on the target mesh: Grasp2Use reaches 89.0\% Top-1 on eyeglasses and 81.1\% on pens, but drops to 8.5\% on cylindrical mugs where roughly 200 functionally similar grasps compete for a single ground-truth ID.
Because some seen-category queries overlap with $S$ training, we also verify strictly held-out validation queries in Appendix~\ref{app:settings}; on queries from unseen objects (knives and sprayers), Grasp2Use still leads both baselines (47.5\% Top-1 and rank 5.61, versus 46.6\% / 14.53 for the binary classifier and 41.2\% / 9.69 for the prior).

\paragraph{(2) Zero-shot transfer to robotic hands.}
We apply the same frozen scorer $S$ to transferred MANO grasps and scorer-blind IK and SPIDER candidates for the Sharpa and Wuji hands across the 30 benchmark tools, constructing $H$ from robot link poses only after generation.
Each hand and generator contributes one candidate per tool, and category means in Fig.~\ref{fig:cross_hand_scores} are weighted by tool count.

For IK, the mean scores are 0.610 on Sharpa and 0.571 on Wuji. For SPIDER, they are 0.568 and 0.518 (Fig.~\ref{fig:cross_hand_scores}). The ordering varies by tool. On Wuji, SPIDER scores higher for drills, screwdrivers, pincers, and sprayers, but its wrench grasp scores only 0.087. No robot grasp in the sprayer or frying pan category clears 0.60. The mean gate ranges from 0.974 to 1.000 across the four robot settings, while the mean residual ranges from 0.010 to 0.136. These scores quantify agreement with a reference. They cannot establish which generator produces a more stable grasp.

The MANO column measures transfer to the benchmark objects, so the human candidate can differ from the reference, accounting for its mean score of 0.697 across the 30 tools.

\paragraph{(3) Ablation of the energy components on incompatible grasps.}
For each of 20 modes, we score the MANO reference against itself and use its IK and SPIDER transfers as robot positives; the MANO ratio therefore describes self-similarity, whereas the robot ratios include transfer error.
We form negatives by exchanging \emph{use} and \emph{handover} or rotating the hand by $180^\circ$ (both perturbation families occur at $L_5$ during training).
On the same candidates, we compare three energy choices---the analytical prior alone (\emph{Prior}), the learned residual alone (\emph{Residual}), and their combination (\emph{Full})---and pool both negative types to compute the ratio of mean positive to mean negative scores and the area under the receiver operating characteristic curve (ROC AUC).

\begin{figure}[t]
  \centering
  \includegraphics[width=\linewidth]{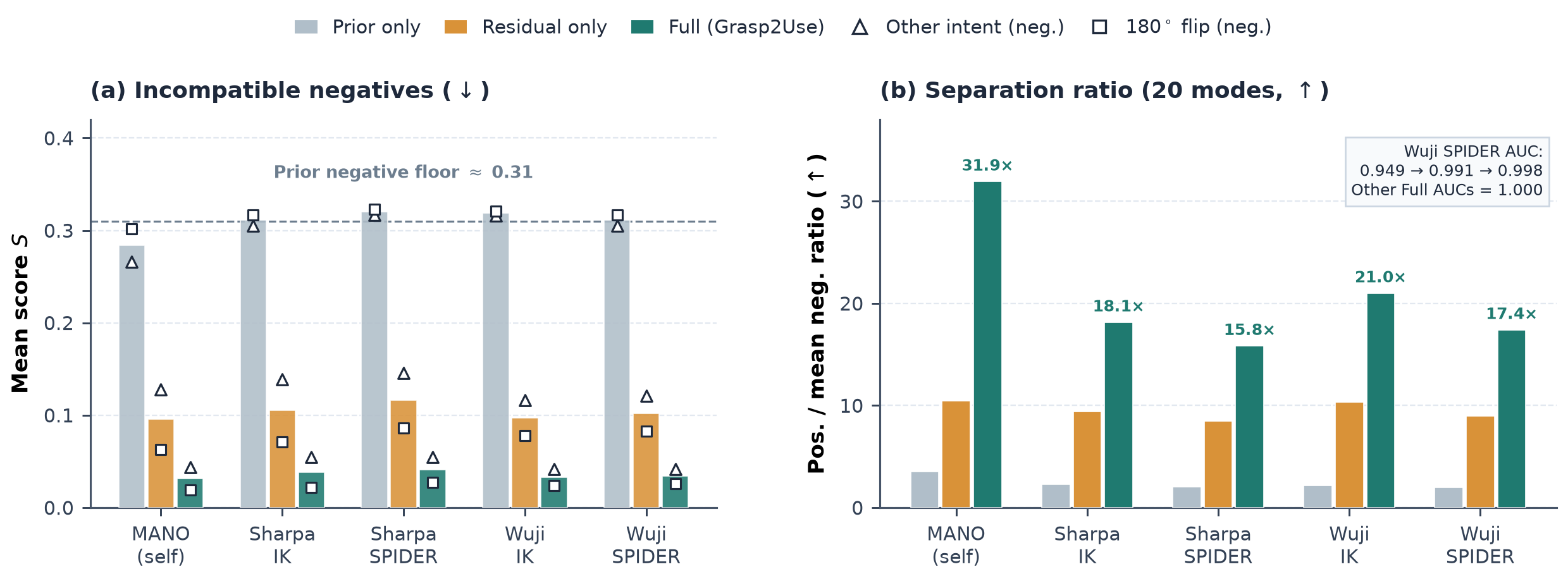}
  \caption{\textbf{Energy-component ablation across 20 modes.} \textbf{(a)} Mean scores on incompatible negatives (bars pool both negative types; triangles mark \emph{other intent} and squares mark $180^\circ$ flips). The analytical prior leaves negatives near $0.31$, whereas the full energy suppresses them below $0.05$. \textbf{(b)} Pooled positive-to-negative separation ratio (ROC AUC shown in the inset; all non-Wuji-SPIDER full models reach $\text{AUC}=1.000$). On matched positives (omitted for clarity), adding the residual barely changes prior scores (MANO: 1.000 vs.\ 0.999; robots: 0.622--0.703 vs.\ 0.594--0.702), whereas the residual alone saturates near 0.91--1.00.}
  \label{fig:energy_ablation}
\end{figure}
As reported in Fig.~\ref{fig:energy_ablation}, the prior achieves an AUC of at least 0.998 in four of five settings. The residual mainly changes score magnitudes. On robot hands, the mean score for a mismatched intent falls from 0.305--0.317 to 0.042--0.055. The largest ranking improvement occurs for Wuji grasps generated by SPIDER, where AUC rises from 0.949 to 0.998.

The score ratio and AUC capture different properties. For example, Sharpa IK has AUC 0.998 with the prior, yet the mean score for an inverted grasp is 0.317. With the full scorer that mean falls to 0.022, while the positive mean changes by only 0.001. Even when the ordering changes little, these different magnitudes affect the reward that a policy can receive for an incompatible grasp.

\subsection{Reference-conditioned multi-intention control}
\label{subsec:exp_rl}
We evaluate deterministic rollouts with a 4\,cm position tolerance and a maximum of six consecutive position and axis-orientation waypoints. The mean count $\npose$ requires lift and pose tracking. The count $\nboth$ additionally requires $S\geq0.65$ in Eq.~\eqref{eq:gated_success}. We report these protocols separately because the grasp requirement can change when the next waypoint appears. The 0.60 threshold in Fig.~\ref{fig:cross_hand_scores} applies only to static grasp scoring.

\paragraph{Changing the requested grasp.}
We compare $\pi$ with SimToolReal and the affordance-only ablation, applying the same frozen evaluator $S$ to all policies at test time. The anchor protocol fixes one reference per mode, the random protocol samples a reference, and the matched protocol holds the initial object pose fixed across the two requests.

\begin{table}[t]
\centering\small
\caption{\textbf{Reference-conditioned control on ten categories.} (a) Trained modes on the full set and its virtual subset. (b) Ten references held out from policy training. Each pass contains 240 episodes.}
\label{tab:rl_sim}
\setlength{\tabcolsep}{3pt}
\begin{tabular*}{\linewidth}{@{\extracolsep{\fill}}l rrrr rrrr@{}}
\toprule
\textbf{(a) Trained modes} & \multicolumn{4}{c}{All 30 tools} & \multicolumn{4}{c}{16 virtual tools}\\
\cmidrule(lr){2-5}\cmidrule(lr){6-9}
Policy and protocol & Lift (\%) & $\nboth$ & $\bmean$ & Sw. (\%) & Lift (\%) & $\nboth$ & $\bmean$ & Sw. (\%)\\
\midrule
SimToolReal, standard & 93.3 & 0.00 & 0.080 & -- & 90.4 & 0.00 & 0.081 & --\\
Without scorer, standard & 96.7 & 0.00 & 0.090 & 68.5 & 94.9 & 0.00 & 0.090 & 69.8\\
$\pi$, anchor & 100.0 & 4.33 & 0.552 & 98.8 & 100.0 & 3.84 & 0.530 & 98.4\\
$\pi$, random & 99.2 & 4.34 & 0.550 & 98.7 & 99.2 & 4.42 & 0.555 & 100.0\\
\midrule
SimToolReal, matched & 99.2 & 0.00 & 0.067 & 48.7 & -- & -- & -- & --\\
Without scorer, matched & 92.9 & 0.01 & 0.084 & 62.8 & -- & -- & -- & --\\
$\pi$, matched & 96.7 & 3.00 & 0.460 & 91.4 & 94.5 & 2.73 & 0.445 & 91.7\\

\bottomrule
\end{tabular*}

\vspace{5pt}
\begin{tabular*}{\linewidth}{@{\extracolsep{\fill}}l r rr r rr@{}}
\toprule
\textbf{(b) Held-out references} & & \multicolumn{2}{c}{Waypoints} & & \multicolumn{2}{c}{Win rate (\%)}\\
\cmidrule(lr){3-4}\cmidrule(lr){6-7}
Policy and protocol & Lift (\%) & $\npose$ & $\nboth$ & Purity & Mean & Peak\\
\midrule
SimToolReal            & 92.5 & 5.03 & 0.00 & 0.730 & -- & --\\
Without scorer         & 95.0 & 5.60 & 0.02 & 0.758 & 58.3 & 55.6\\
\addlinespace[3pt]
$\pi$, anchor        & 83.3 & 3.56 & 0.83 & 0.840 & 67.0 & 74.0\\
$\pi$, random        & 93.3 & 3.58 & 0.74 & 0.799 & 72.7 & 79.1\\
$\pi$, matched poses & 84.2 & 3.45 & 0.66 & 0.785 & 61.7 & 70.2\\
\bottomrule
\end{tabular*}
\tabnote{Standard denotes the original unpaired baseline evaluation. Purity is the fraction of soft contact on the target in the scorer field (\texttt{aff\_purity}). A win requires the rollout conditioned on the held-out reference to outscore both trained-mode rollouts on that reference, using either the episode mean or peak. Dashes indicate unreported comparisons.}
\end{table}

\paragraph{Task outcomes and alignment.}
Lift and $\npose$ measure performance without imposing a score threshold. Mean score $\bmean$, switching accuracy (Sw.), $\nboth$, and target purity measure alignment with the reference. Sw.\ measures agreement with the requested mode across \emph{use} and \emph{handover} conditions. SimToolReal receives no reference, so we assign the requested mode only for evaluation. Its matched result of 48.7\% is close to the 50\% two-choice baseline and does not imply that it can switch on command.

With anchor references, $\pi$ lifts all tools and completes 4.33 waypoints on average, with 65.8\% of episodes completing all six (Table~\ref{tab:rl_sim}). Under matched initial poses, switching accuracy falls from 98.8\% to 91.4\%, compared with 62.8\% without scoring and 48.7\% for SimToolReal. The paired \emph{use} and \emph{handover} rollouts differ in wrist pose by 32.8\,cm and $114.9^\circ$ in the object frame. SimToolReal lifts in 99.2\% of matched trials and reaches 5.95 pose-only waypoints, yet it scores 0.067 on average and completes none with the grasp requirement. The ablation achieves 92.9\% lift, a mean score of 0.084, and $\nboth=0.01$.

\paragraph{References withheld from the policy.}
$S$ saw all ten references during fitting. Three specify an intent absent from policy training for that tool (pincer hold, drill liftup, and sprayer hold). Seven specify new contact locations for handover, including the blade of a knife. With anchor evaluation, $\pi$ improves contact purity over the ablation from 0.758 to 0.840, but completes fewer pose-only waypoints (3.56 versus 5.60). Requiring both pose and score reduces its count to 0.83. Thus, the gain in reference alignment on these queries comes with a loss in pose tracking. The matched $\npose$ and $\nboth$ counts answer different questions and cannot quantify this trade-off on their own.

\subsection{Disturbance-robust articulated tool actuation}
\label{sec:actuation_stability}
We evaluate the six articulated tools in simulation (Table~\ref{tab:actuation_stability}) to test whether scorer-guided grasps improve physical robustness after task-specific post-training.
Success is determined solely from trigger motion, independently of the grasp scorer: each episode requires five consecutive press--release cycles, where a press must reach at least 80\% of trigger travel for 0.25\,s followed by a release below 15\%.

\paragraph{Post-training and disturbance protocol.}
We post-train all three policies under the same contact physics, observation and action delays, and a per-category trigger curriculum that raises the press threshold from 0.40 to 0.80 with at least 5,000 parallel steps per level and no external disturbances.
To give the baseline access to trigger state, we extend the SimToolReal checkpoint with five zero-initialized privileged inputs encoding the current trigger angle, press command, and 3D trigger-to-palm offset (\emph{SimToolReal + 5D}).
The affordance-only ablation (\emph{Without scorer}) and Grasp2Use start from their respective grasp-acquisition checkpoints and omit privileged trigger coordinates, with only Grasp2Use retaining the grasp-quality constraint.
Because the policies enter post-training with different initial grasp behaviors and observation sets, we report end-to-end physical outcomes rather than attributing the full gap to a single reward term.

At test time, we run 20 trials per tool, method, and disturbance level (120 per method per level; 1,440 trials total).
The $0g$ setting adds no external wrench, while $1g$--$3g$ apply random mass-scaled forces and torques with probability 0.25 from the first press command onward under standard gravity, using force scales of 10, 20, and 30\,m/s$^2$ and torque factors of 1.5, 3.0, and 4.5, respectively.
To summarize overall robustness, we pool equal numbers of trials across all six tools and nonzero disturbance levels and report approximate 95\% Wilson confidence intervals for each fixed checkpoint (per-intensity intervals and per-tool breakdowns appear in Table~\ref{tab:intervals}; these intervals reflect binomial sampling uncertainty and do not capture cross-seed variance).

\begin{table}[t]
\centering\small
\caption{\textbf{Five-cycle tool actuation in simulation.} Success and fall rates are grouped by category and disturbance level. Table~\ref{tab:intervals} gives individual tools and confidence intervals.}
\label{tab:actuation_stability}
\setlength{\tabcolsep}{2.7pt}
\begin{tabular*}{\linewidth}{@{\extracolsep{\fill}}ll rrrr rrr@{}}
\toprule
\multicolumn{2}{@{}l}{\textbf{By category}}&\multicolumn{4}{c}{Success (\%) \tup\enspace (mean time in s)}&\multicolumn{3}{c}{Falls (\%) \tdn}\\
\cmidrule(lr){3-6}\cmidrule(lr){7-9}
Tools & Method & $0g$ & $1g$ & $2g$ & $3g$ & $1g$ & $2g$ & $3g$\\
\midrule
All six & SimToolReal + 5D & 95.0 (4.05) & 15.0 (5.59) & 0.0 (--) & 0.0 (--) & 75.8 & 70.8 & 61.7 \\
 & Without scorer & \textbf{95.8} (3.15) & 60.8 (4.40) & 38.3 (5.53) & 26.7 (6.82) & 35.0 & 44.2 & 42.5 \\
 & Grasp2Use & 93.3 (3.61) & \textbf{83.3} (4.46) & \textbf{77.5} (6.14) & \textbf{56.7} (6.36) & \textbf{12.5} & \textbf{12.5} & \textbf{17.5} \\
\midrule
Drills & SimToolReal + 5D & \textbf{96.7} (3.82) & 26.7 (5.71) & 0.0 (--) & 0.0 (--) & 65.0 & 73.3 & 56.7 \\
 & Without scorer & \textbf{96.7} (3.13) & \textbf{95.0} (4.51) & 68.3 (5.54) & 51.7 (6.87) & \textbf{5.0} & 20.0 & 25.0 \\
 & Grasp2Use & 95.0 (3.36) & \textbf{95.0} (4.36) & \textbf{93.3} (5.23) & \textbf{90.0} (6.55) & \textbf{5.0} & \textbf{5.0} & \textbf{3.3} \\
\midrule
Sprayers & SimToolReal + 5D & 93.3 (4.30) & 3.3 (4.61) & 0.0 (--) & 0.0 (--) & 86.7 & 68.3 & 66.7 \\
 & Without scorer & \textbf{95.0} (3.16) & 26.7 (4.01) & 8.3 (5.49) & 1.7 (5.17) & 65.0 & 68.3 & 60.0 \\
 & Grasp2Use & 91.7 (3.86) & \textbf{71.7} (4.59) & \textbf{61.7} (7.52) & \textbf{23.3} (5.63) & \textbf{20.0} & \textbf{20.0} & \textbf{31.7} \\
\bottomrule
\end{tabular*}

\tabnote{Under standard gravity, $1g$--$3g$ apply random mass-scaled wrench perturbations with force scales of 10--30\,m/s$^2$. Mean time is conditional on completing all five cycles. A dash indicates no successes. Bold marks the highest success and lowest fall rates within each tool group, including ties.}
\end{table}

\begin{figure}[t]
  \centering
  \includegraphics[width=\linewidth]{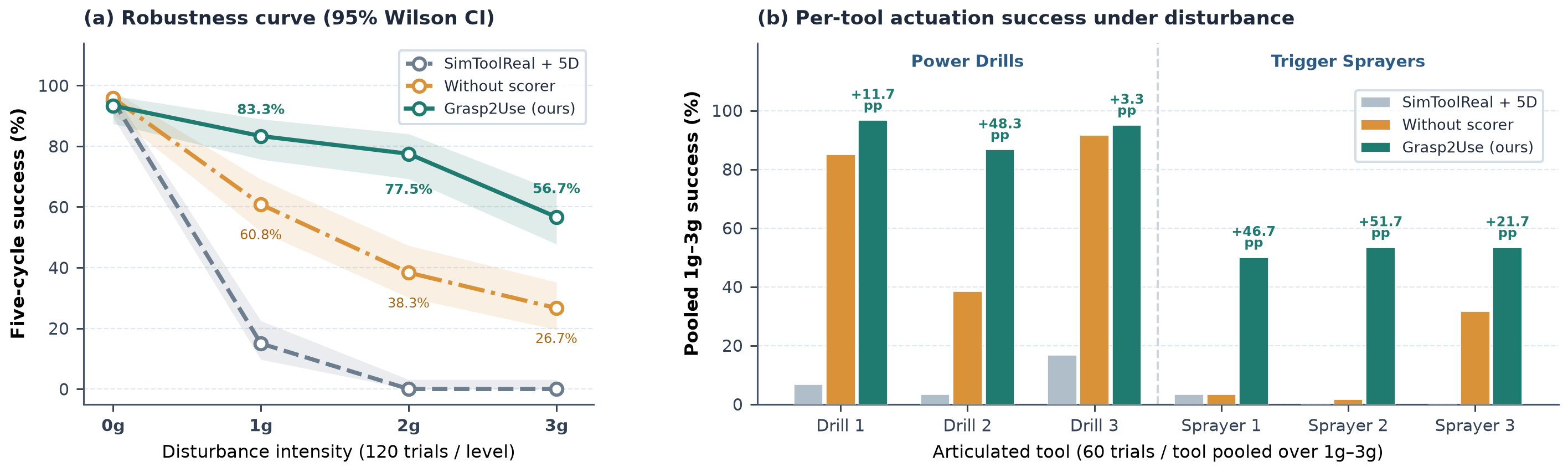}
  \caption{\textbf{Five-cycle tool actuation robustness under disturbance.} \textbf{(a)} Success rate across disturbance intensities $0g$--$3g$ (120 trials per method per level) with shaded 95\% Wilson confidence intervals. \textbf{(b)} Per-tool success rates pooled over $1g$--$3g$, with percentage-point (pp) gains of Grasp2Use over the unscored ablation annotated above each bar (computed from underlying counts before rounding).}
  \label{fig:tool_deltas}
\end{figure}

\paragraph{Actuation robustness across disturbance levels and tools.}
Without disturbances ($0g$), all three methods perform comparably, with success rates ranging from 93.3\% for Grasp2Use to 95.8\% for the unscored ablation (Table~\ref{tab:actuation_stability}).
Once external wrenches are introduced, however, a wide gap emerges: pooling the three nonzero levels yields \textbf{72.5\%} five-cycle success for Grasp2Use (261/360, 95\% CI 67.7--76.9\%), compared with 41.9\% without the scorer (151/360, 95\% CI 37.0--47.1\%) and 5.0\% for SimToolReal + 5D (18/360, 95\% CI 3.2--7.8\%).
Overall, Grasp2Use outperforms the ablation by 30.6 percentage points, with per-tool gains ranging from 3.3 to 51.7 points (Fig.~\ref{fig:tool_deltas}), while cutting the fall rate at $2g$ from 44.2\% to 12.5\%.
(Because completion times are averaged only over successful trials, each method's reported time reflects a different subset of trials.)

The magnitude of improvement also varies markedly across tool categories and disturbance intensities.
At $1g$, both Grasp2Use and the ablation achieve 95.0\% success on drills, whereas Grasp2Use already leads by 45.0 percentage points on sprayers; at $3g$, the margin reaches 38.3 points on drills and 21.7 points on sprayers.
Moreover, the strongest disturbance exposes a sharp gap between tool types: Grasp2Use completes all five cycles in 54 of 60 drill trials (90.0\%), compared with only 14 of 60 sprayer trials (23.3\%).
With 19 falls across those 60 sprayer trials, at least 27 trials (45.0\%) fail to finish five cycles despite retaining the bottle, showing that holding an object securely does not by itself guarantee sustained trigger access under large disturbances.

\section{Discussion and Limitations}
\label{sec:discussion}
\paragraph{What a single reference specifies.}
A static frame can identify an intended contact region and finger arrangement without prescribing the approach. It can also encode incidental choices. Different palm orientations and finger placements may serve the same function. Since the residual can only lower the prior's score, a useful alternative that lies far from the reference may receive little reward. A set of distinct references could represent such alternatives without averaging incompatible contact patterns.

\paragraph{Scope of the comparisons.}
The negatives in Fig.~\ref{fig:energy_ablation} overlap with the training perturbation families. High AUC on these examples leaves open whether the scorer can distinguish a usable grasp from a near miss, such as an index finger just beyond the trigger. Secs.~\ref{subsec:exp_rl} and~\ref{sec:actuation_stability} report a single trained policy per condition. Repeated evaluation of a fixed checkpoint cannot measure sensitivity to the training seed.

\paragraph{What the metrics establish.}
Several metrics reuse the training score. These metrics measure reference alignment, which alone cannot establish tool usability. The trigger experiment provides an independent outcome for six tools from two categories after task-specific training. The policies differ in initialization and training conditions, so the comparison evaluates the full training procedures. A controlled comparison with a prior-only baseline would help isolate the residual's contribution to control.

\paragraph{Transfer beyond simulation.}
We score two hands but train policies only on simulated Sharpa. Both hands share six anatomical groups. Other hand designs may require a new grouping. The method also assumes access to object geometry, a reference region, and hand and object poses. Errors in pose estimation, friction, compliance, and actuator response could all change which contacts persist during trigger travel. Hardware transfer remains untested.

\section{Conclusion}
\label{sec:conclusion}
Grasp2Use uses a single human grasp to specify the contact pattern a robot should maintain while moving a tool. An analytical distance provides fine resolution near the reference, and a learned residual lowers scores for mismatched contacts. The same frozen scorer evaluates grasps from two robotic hands without paired robot training data. In simulation, a Sharpa policy changes its grasp when the requested reference and region change. Across six tools under disturbance, five-cycle actuation success rose from 41.9\% without scoring to 72.5\% with Grasp2Use. Sprayer failures show that retaining the tool alone does not ensure trigger access.

\begingroup
\linespread{1}\small
\setlength{\parskip}{0pt}
\let\originalbibliography\thebibliography
\renewcommand{\thebibliography}[1]{\originalbibliography{#1}\setlength{\itemsep}{4pt}\setlength{\parsep}{0pt}}
\bibliographystyle{ieeetr}
\bibliography{references}
\endgroup

\clearpage
\appendix
\setcounter{table}{0}
\renewcommand{\thetable}{A\arabic{table}}
\renewcommand{\theHtable}{app.\arabic{table}}
\begin{table}[t]
\centering\small
\caption{\textbf{Training and evaluation settings.} Reward coefficients apply to the grasp and pose task. The waypoint threshold is the evaluation value.}
\label{tab:settings}
\begin{tabular*}{\linewidth}{@{\extracolsep{\fill}}lr lr@{}}
\toprule
Reward term & Value & Geometry and control & Value\\
\midrule
Peak improvement $\lambda_{\mathrm{pot}}$ & 400 & Object points & 128\\
Base waypoint bonus & 1,000 & Control frequency & 60\,Hz\\
Bonus floor $\beta_{\min}$ & 0.4 & Position tolerance & 4\,cm\\
Fingertip approach & 50 & Axis tolerance & $60^\circ$\\
Keypoint tracking & 600 & Evaluation gate & 0.65\\
Lift progress & 300 & Waypoints per episode & 6\\
\bottomrule
\end{tabular*}
\end{table}

\section{Implementation and additional results}
\label{app:settings}
\paragraph{Reward and evaluation.}
Table~\ref{tab:settings} lists the coefficients used with Eq.~\eqref{eq:shaping}. At the minimum multiplier a completed waypoint earns 400 of the 1,000 available bonus units. At $S_{\mathrm{latest}}=0.65$, the same bonus is 790. The bonus scales continuously, whereas Eq.~\eqref{eq:gated_success} imposes a separate threshold on completion. The training curriculum varies this threshold by mode.

\paragraph{Axis tracking.}
For unit vectors $\mathbf a_o$ and $\mathbf a_g$ along the current and desired object axes, the principal-axis error can be written as
\[
  \theta_{\mathrm{ax}}=\arccos\!\left(\operatorname{clip}
  (\mathbf a_o^\top\mathbf a_g,-1,1)\right).
\]
Rotating the hand and object together about the object axis can leave this error unchanged. The waypoint count therefore tests position and axis tracking. Reference alignment can still depend on finger placement around the object.

\paragraph{Reward bounds.}
Writing $u_t$ for the last time the scorer was evaluated at or before bonus computation, $S_{\mathrm{latest}}=S_{u_t}$. Because $0\leq S_{u_t}\leq1$, the scaled bonus lies in $[0.4 B_t,B_t]$ for nonnegative $B_t$. A new peak from 0.50 to 0.65 after lift adds $400(0.65-0.50)=60$ reward units. Subsequent steps at the same score earn no peak reward.

\paragraph{Contact and energy.}
For an object sample, the 20 field entries comprise three position coordinates, three normal components, one mask bit, twelve contact responses, and one peak finger response. The physical gate combines three tests. Finger order checks lateral crossings, engagement checks how many groups participate, and clamping tests opposition between the fingers and the thumb or palm. The separate gate can lower the score even when the learned residual is small.

\paragraph{Split accounting.}
The scorer $S$ uses eight perturbation sequences per human grasp, giving 2,152 fitting and 392 validation sequences. The 35 validation queries in Table~\ref{tab:oakink_33cat} are the subset of the 49 validation grasps with transfer correspondences. The 30 object-level queries are a subset of those 35 and must not be counted twice.

\begin{table}[t]
\centering\footnotesize
\caption{\textbf{Score profiles for 20 training grasps.} Offsets decrease from left to right. Gated scores multiply raw scores by $\gate$.}
\label{tab:fullsweep}
\setlength{\tabcolsep}{2.0pt}
\begin{tabular*}{\linewidth}{@{\extracolsep{\fill}}lrrrrrrrrrrrrr@{}}
\toprule
\textbf{Approach (cm)} & 12 & 10 & 8 & 6 & 4 & 3 & 2 & 1.5 & 1 & 0.5 & 0 & Inc. (\%) & $\Delta_{\mathrm{near}}$ \\
\midrule
Binary, raw & 0.080 & 0.080 & 0.080 & 0.078 & 0.344 & 0.617 & 0.857 & 0.866 & 0.869 & 0.871 & 0.872 & 77.5 & 0.015 \\
Binary, gated & 0.000 & 0.001 & 0.004 & 0.014 & 0.275 & 0.518 & 0.809 & 0.850 & 0.859 & 0.871 & 0.872 & 98.0 & 0.064 \\
\addlinespace[2pt]
Prior, raw & 0.521 & 0.528 & 0.532 & 0.555 & 0.616 & 0.660 & 0.723 & 0.767 & 0.824 & 0.897 & 1.000 & 93.0 & 0.277 \\
Prior, gated & 0.000 & 0.005 & 0.026 & 0.099 & 0.344 & 0.526 & 0.682 & 0.752 & 0.814 & 0.897 & 1.000 & 98.5 & 0.319 \\
\addlinespace[2pt]
Full, raw & 0.148 & 0.155 & 0.176 & 0.264 & 0.491 & 0.626 & 0.721 & 0.767 & 0.823 & 0.896 & 0.999 & \textbf{95.5} & \textbf{0.278} \\
Full, gated & 0.000 & 0.001 & 0.009 & 0.054 & 0.290 & 0.502 & 0.680 & 0.751 & 0.814 & 0.896 & 0.999 & \textbf{99.5} & \textbf{0.320} \\
\bottomrule
\end{tabular*}

\vspace{4pt}
\begin{tabular*}{\linewidth}{@{\extracolsep{\fill}}lrrrrrrrrrrr@{}}
\toprule
\textbf{Rotation ($^\circ$)} & 90 & 75 & 60 & 45 & 30 & 20 & 12 & 6 & 0 & Inc. (\%) & $\Delta_{\mathrm{near}}$ \\
\midrule
Binary, raw & 0.081 & 0.080 & 0.079 & 0.216 & 0.602 & 0.789 & 0.869 & 0.871 & 0.872 & 74.4 & 0.003 \\
Binary, gated & 0.081 & 0.080 & 0.079 & 0.213 & 0.602 & 0.789 & 0.869 & 0.871 & 0.872 & 73.8 & 0.003 \\
\addlinespace[2pt]
Prior, raw & 0.467 & 0.504 & 0.551 & 0.608 & 0.674 & 0.724 & 0.803 & 0.884 & 1.000 & 96.3 & 0.197 \\
Prior, gated & 0.467 & 0.504 & 0.551 & 0.592 & 0.674 & 0.724 & 0.803 & 0.884 & 1.000 & 95.6 & 0.197 \\
\addlinespace[2pt]
Full, raw & 0.107 & 0.156 & 0.250 & 0.419 & 0.620 & 0.698 & 0.798 & 0.883 & 0.999 & \textbf{96.9} & \textbf{0.201} \\
Full, gated & 0.107 & 0.156 & 0.250 & 0.406 & 0.620 & 0.698 & 0.798 & 0.883 & 0.999 & \textbf{96.3} & \textbf{0.201} \\
\bottomrule
\end{tabular*}
\tabnote{Inc. is the percentage of adjacent pairs with a strict increase, computed before averaging over grasps. $\Delta_{\mathrm{near}}$ uses unrounded scores. Bold highlights the best result for each gate setting.}
\end{table}

\paragraph{Interpreting the sweeps.}
Table~\ref{tab:fullsweep} includes raw scores before the gate and scores after applying it. With 20 anchors, each approach profile gives 200 adjacent comparisons and each rotation profile gives 160. For a sequence $s_0,\ldots,s_K$ ordered toward the reference, we compute the increasing fraction as $K^{-1}\sum_{j=1}^K\ind[s_j>s_{j-1}]$ and average across anchors. Equal values after rounding can hide small increases.

\paragraph{Effect of the gate.}
At 12\,cm the raw prior still gives 0.521 while the gated prior rounds to zero. At a $90^\circ$ rotation, the raw and gated prior both give 0.467. The gate therefore has different effects on proximity and orientation errors. A large rotation can leave multiple fingers engaged even when the orientation is incompatible with the reference.

\paragraph{Retrieval protocol.}
The target pool on a virtual object contains $N$ candidates. A uniformly random ordering has top-1 probability $1/N$, expected rank $(N+1)/2$, and expected reciprocal rank $N^{-1}\sum_{k=1}^{N}1/k$. We compute these expectations for each pool before averaging. Exact-ID retrieval is sensitive to the number of plausible alternatives on the target mesh.

\paragraph{Reading the separation scores.}
Table~\ref{tab:oakink_33cat} reports matching and mismatching scores separately. A handover grasp can score lower than a use grasp in absolute terms while still distinguishing parts well. For example, the mean matching-part score is 0.274 for handover and 0.284 for use. The corresponding mismatching scores are 0.048 and 0.108. The smaller mismatching score gives handover a larger gap.

\paragraph{Failure cases.}
For lotion pumps, top-1 accuracy is 15.3\% against 1.0\% chance, compared with 41.7\% for MANO keypoints. For mugs the corresponding rates are 8.5\%, 0.5\%, and 27.1\%. Several configurations on a cylindrical surface can match the same region, while the retrieval metric credits only one transferred ID.

\clearpage
\begin{table}[t]
\centering\small
\caption{\textbf{Five-cycle success by disturbance intensity.} Entries give successful trials and approximate 95\% Wilson intervals in percent. Pooled results exclude the undisturbed condition.}
\label{tab:intervals}
\setlength{\tabcolsep}{3pt}
\begin{tabular*}{\linewidth}{@{\extracolsep{\fill}}lr ccc@{}}
\toprule
Level & Trials & SimToolReal + 5D & Without scorer & Grasp2Use\\
\midrule
$0g$ & 120 & 114 [89.5--97.7] & 115 [90.6--98.2] & 112 [87.4--96.6]\\
$1g$ & 120 & 18 [9.7--22.5] & 73 [51.9--69.1] & 100 [75.7--88.9]\\
$2g$ & 120 & 0 [0.0--3.1] & 46 [30.1--47.3] & 93 [69.2--84.1]\\
$3g$ & 120 & 0 [0.0--3.1] & 32 [19.6--35.2] & 68 [47.7--65.2]\\
Pooled & 360 & 18 [3.2--7.8] & 151 [37.0--47.1] & 261 [67.7--76.9]\\
\bottomrule
\end{tabular*}
\par\medskip
\setlength{\tabcolsep}{2.1pt}
\begin{tabular*}{\linewidth}{@{\extracolsep{\fill}}ll rrr rrr rrr rrr rrr@{}}
\toprule
\multicolumn{2}{@{}l}{\textbf{By tool}} & \multicolumn{3}{c}{$0g$} & \multicolumn{3}{c}{$1g$}
& \multicolumn{3}{c}{$2g$} & \multicolumn{3}{c}{$3g$} & \multicolumn{3}{c}{G falls (\%)}\\
\cmidrule(lr){3-5}\cmidrule(lr){6-8}\cmidrule(lr){9-11}\cmidrule(lr){12-14}\cmidrule(lr){15-17}
Tool & ID & S & A & G & S & A & G & S & A & G & S & A & G & $1g$ & $2g$ & $3g$\\
\midrule
Drill & \texttt{Y27035} & \textbf{95} & \textbf{95} & \textbf{95} & 20 & 95 & \textbf{100} & 0 & \textbf{100} & 95 & 0 & 60 & \textbf{95} & 0 & 0 & 0 \\
 & \texttt{o27100} & \textbf{100} & \textbf{100} & 95 & 10 & \textbf{100} & 90 & 0 & 15 & \textbf{90} & 0 & 0 & \textbf{80} & 10 & 10 & 5 \\
 & \texttt{o27111} & \textbf{95} & \textbf{95} & \textbf{95} & 50 & 90 & \textbf{95} & 0 & 90 & \textbf{95} & 0 & \textbf{95} & \textbf{95} & 5 & 5 & 5 \\
\midrule
Sprayer & \texttt{A01001} & \textbf{100} & \textbf{100} & \textbf{100} & 10 & 10 & \textbf{70} & 0 & 0 & \textbf{50} & 0 & 0 & \textbf{30} & 30 & 25 & 40 \\
 & \texttt{A01006} & 85 & \textbf{90} & \textbf{90} & 0 & 5 & \textbf{70} & 0 & 0 & \textbf{70} & 0 & 0 & \textbf{20} & 20 & 15 & 25 \\
 & \texttt{s01103} & \textbf{95} & \textbf{95} & 85 & 0 & 65 & \textbf{75} & 0 & 25 & \textbf{65} & 0 & 5 & \textbf{20} & 10 & 20 & 30 \\
\bottomrule
\end{tabular*}

\tabnote{The lower panel gives success (\%) for SimToolReal + 5D (S), the ablation without scoring (A), and Grasp2Use (G). Per-tool fall rates are shown for G. Bold marks the highest success rate per tool and intensity, including ties.}
\end{table}

\paragraph{Actuation counts.}
Table~\ref{tab:intervals} reports uncertainty for a fixed policy using evaluation trials as the sampling unit. For $k$ successes in $n$ trials, let $\hat p=k/n$ and $z=1.96$. The two Wilson limits are
\[
 \frac{\hat p+z^2/(2n)\ \pm\ z\sqrt{\hat p(1-\hat p)/n+z^2/(4n^2)}}{1+z^2/n}.
\]
Pooling nonzero levels gives each tool equal weight. At a single level and for a single tool, one successful trial changes the reported success rate by five percentage points.

\paragraph{Interpreting conditional times.}
For example, at $2g$ the mean times in Table~\ref{tab:actuation_stability} cover 46 successful trials for the ablation and 93 for Grasp2Use. These subsets can differ in difficulty. A comparison of time on common successes would require matched trial identifiers.

\end{document}